\documentclass[letterpaper]{article}
\usepackage[ccby]{aaai2027}
\usepackage[hyphens]{url}
\usepackage{graphicx}
\usepackage{natbib}
\usepackage{caption}
\usepackage{amsmath}
\usepackage{amssymb}
\usepackage{booktabs}
\usepackage{multirow}

\newcommand{\PaperTitle}{Rethinking Domain-Incremental Learning for IRSTD: A Cross-Platform Domain-Variant Channel Decorrelation Method}
\title{\PaperTitle}
\author{%
    Yuji Wang, Ruojing Li, Xiangqian Liu, Rixiang Ni, Zhengxing Long\\
    Yan Zhang, Boyang Li\corresponding, Hao Chang\corresponding
}
\newcommand{\PaperAffiliation}{%
    National University of Defense Technology\\
    \{wangyuji, liboyang20, changhao281\}@nudt.edu.cn
}
\affiliations{\PaperAffiliation}

\begin{document}

\maketitle
\pdfoutline goto page \thepage\space {/Fit} {Main Paper}

\begin{abstract}
Infrared small target detection (IRSTD) methods have achieved impressive performance, but existing models often suffer from severe catastrophic forgetting and performance degradation when transferred to emerging domains (e.g., from air-based to space-based platforms). To address these challenges, we define the Cross-Platform Domain-Incremental Learning (CP-DIL) task. Unlike conventional dataset-level incremental learning, the intrinsic difficulty of CP-DIL lies in domain gaps induced by platform-inherent discrepancies---such as sensors, wavebands, and observation geometries---rather than nominal distribution shifts between benchmarks. Therefore, we propose a novel Cross-Platform Domain-Variant Channel Decorrelation method for IRSTD. Specifically, we first design a Complexity-Guided Domain-Aware Replay (CDAR) strategy. This strategy selects representative samples as historical knowledge by evaluating infrared small-target characteristics (i.e., background complexity, platform-level detection difficulty, and sample-level detection scores). Then, we introduce a Target-Aware Domain-Variant Channel Decorrelation (T-DVCD) module.
This module identifies unstable channel relations by comparing platform-wise mean covariances of current and replay samples. It selectively decorrelates these relations and uses local sparse responses to reduce penalties on potentially target-sensitive channels.
Furthermore, we develop IRSTD-CP, the first specialized cross-platform benchmark, containing 4,290 samples across space-, air-, and land-based environments.
Experimental results demonstrate that our method effectively alleviates historical-domain forgetting and improves overall detection performance compared with existing incremental learning methods.
\end{abstract}

\begin{links}
    \link{Code}{https://github.com/ArsenalWYJ/CP-DIL}
\end{links}

\section{Introduction}
\label{sec:introduction}

Infrared Small Target Detection (IRSTD) is widely used in various applications, including land-based anti-UAV systems \cite{zhao2023uav}, air-based surveillance \cite{wu2023mtunet}, and space-based navigation \cite{kou2023survey}.
However, models trained on one observation platform may perform poorly on unseen platforms, while adaptation to new platforms may cause catastrophic forgetting of historical knowledge \cite{wang2024clsurvey}.
For example, the distinct physical conditions between land- and space-based observation platforms induce substantial distribution gaps across domains.
This motivates domain-incremental learning (DIL) for IRSTD to balance historical knowledge retention and new-domain adaptation.
\begin{figure}[t]
    \centering\includegraphics[width=\columnwidth]{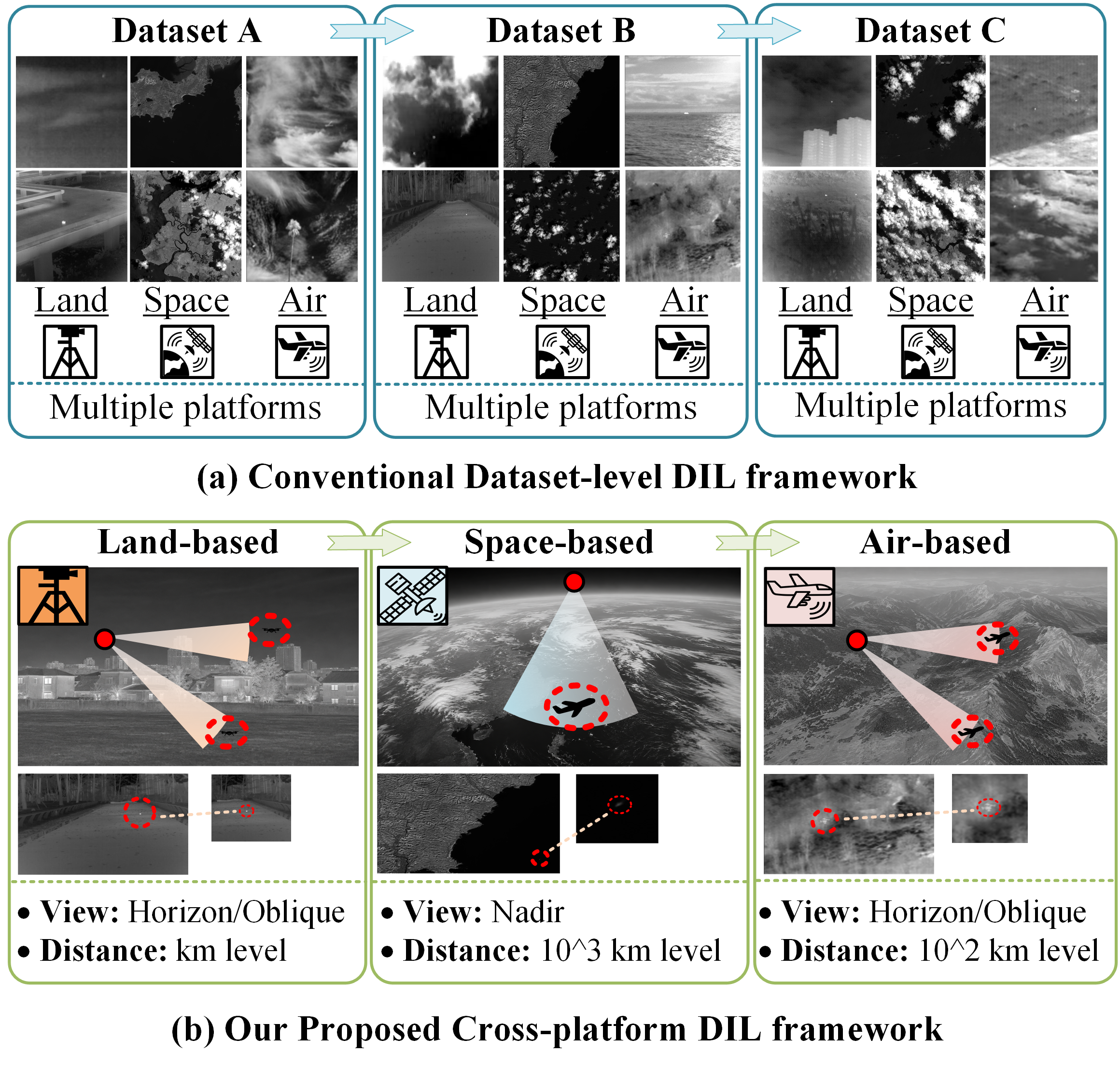}
    \caption{An illustration of the proposed cross-platform domain-incremental learning task. Platform-specific sensors, wavebands, and observation geometries introduce substantial domain gaps.}
    \label{fig:motivation_1}
\end{figure}

Incremental learning aims to acquire knowledge from sequential data while avoiding catastrophic forgetting
\cite{mccloskey1989catastrophic}.
Domain-incremental learning (DIL) considers a fixed task and output space with continuously shifting input distributions
\cite{shi2023udil,jeeveswaran2024gradual}. Conventional DIL paradigms typically adopt experience replay
\cite{buzzega2020der}, knowledge distillation \cite{liu2023cldetr}, and parameter regularization
\cite{kirkpatrick2017ewc} to balance historical knowledge retention and emerging-domain adaptation. However, while existing approaches primarily focus on knowledge transfer between different datasets, real-world deployment mainly focuses on platform-level transitions \cite{duan2026comoe,chen2026loddis}. Unlike generic objects with distinct visual features---such as color, shape, and texture---infrared small targets lack obvious textures \cite{kou2023survey} and are highly sensitive to profound domain gaps induced by platform-specific sensors, observation geometries (e.g., distances), and target characteristics \cite{zhang2022isnet,liu2024sls}. These factors drastically amplify discrepancies in background distributions and small-target characteristics, making the study of cross-platform domain-incremental learning (CP-DIL) essential for robust real-world applications \cite{lu2025generalizable,chen2026loddis}.

\textbf{Cross-platform incremental learning in IRSTD faces two distinct challenges}. (1) \textit{Representative historical sample selection}: Selecting representative samples is essential for incremental learning \cite{liu2023abr,sun2025activeddc}. For IRSTD, however, evaluating sample importance should extend beyond the target itself. The effectiveness of an image for experience replay is a multifaceted function of its detection performance, background clutter, and the aggregate difficulty of its platform. Conventional replay mechanisms, such as random sampling or uniform ranking \cite{buzzega2020der}, often fail to represent images with highly cluttered backgrounds or those from ``hard'' domains where detection is inherently more difficult \cite{sun2025activeddc}. This under-representation leads to a loss of critical historical knowledge during platform transitions. (2) \textit{Preservation and Transfer of Platform-Invariant Knowledge}: Once representative samples are selected, the model must effectively transfer stable, platform-invariant knowledge to new domains. We find that platform variation can affect both channel responses and their correlations.
Existing selective decorrelation techniques suppress domain-sensitive feature relations \cite{choi2021robustnet,li2023cardiac}. However, channel relations exhibiting large cross-platform variations may also contain discriminative cues of infrared small targets. Directly suppressing these relations may therefore weaken useful target responses.
Given that infrared targets lack stable textures and appear only as spatially sparse peak responses, feature constraints must be target-aware: they should suppress domain-variant background relations while preserving target-sensitive channels \cite{li2023dnanet,liu2024sls}.

Based on the above analysis, as illustrated in Fig.~\ref{fig:motivation_1}, cross-platform incremental learning demands both representative old-domain samples for replay and a target-aware mechanism to suppress feature relationships that shift across observation platforms.
To this end, we propose Cross-Platform Domain-Variant Channel Decorrelation (CP-DVCD) for IRSTD, while combines historical knowledge replay with platform-invariant feature transfer.
\textbf{(1) IRST characteristic-guided historical knowledge replay}: we propose a Complexity-Guided Domain-Aware Replay (CDAR) strategy that organizes candidate samples according to background complexity, allocates memory quotas based on platform-level detection difficulty, and selects representative samples using sample-level detection scores. Prediction distillation on the selected replay samples further preserves old-platform responses. \textbf{(2) Platform-invariant feature transfer}: we propose a Target-Aware Domain-Variant Channel Decorrelation (T-DVCD) module that identifies channel relations whose covariance varies significantly across platforms and selectively decorrelates these relations. A Sparse Target Response Score (STRS) measures localized sparse channel responses and reduces the decorrelation penalty on potentially target-sensitive channels. CDAR improves old-domain knowledge replay, while T-DVCD promotes cross-platform feature transfer without indiscriminately suppressing small-target cues.

To the best of our knowledge, this is the first study of cross-platform domain-incremental learning for IRSTD. The main contributions are summarized as follows:

\begin{itemize}
    \item We rethink domain-incremental learning for infrared small target detection and propose a novel Cross-Platform Domain-Variant Channel Decorrelation (CP-DVCD) method.

     \item We design the CDAR replay strategy and the T-DVCD feature constraint. CDAR allocates replay slots by detection difficulty across complexity levels and among platforms within each level, while T-DVCD selectively decorrelates domain-variant channel relations under the guidance of the STRS measures.

    \item We conduct experiments on three observation platforms, namely land-, air-, and space-based platforms. Extensive experiments under multiple domain arrival orders demonstrate that CP-DVCD effectively alleviates historical-domain forgetting while maintaining strong adaptation to newly arriving platforms.
\end{itemize}

\section{Related Work}
\label{sec:related_work}

\subsection{Continual and Domain-Incremental Learning}
\label{sec:Continual_Domain-Incremental_Learning}

Continual Learning (CL) aims to mitigate catastrophic forgetting during sequential learning \cite{mccloskey1989catastrophic}. Common approaches include parameter regularization, architectural adaptation, and experience replay \cite{wang2024clsurvey}, represented by EWC \cite{kirkpatrick2017ewc} and DER \cite{buzzega2020der}. Domain-Incremental Learning (DIL) addresses distribution shifts under a fixed task and label space \cite{vandeven2022three}. UDIL \cite{shi2023udil}, DARE \cite{jeeveswaran2024gradual}, and DCE \cite{li2025dce} mainly focus on classification, whereas dense prediction requires preserving spatially localized responses \cite{yuan2024surveycss}.

Continual segmentation includes MiB \cite{cermelli2020mib}, studies of forgetting under adverse weather \cite{kalb2023forgetting}, graph-space constraints \cite{huang2024rsdil}, and domain-adaptive learning \cite{liu2025trafficdil}. Incremental detection includes CL-DETR \cite{liu2023cldetr}, ABR \cite{liu2023abr}, OSR \cite{yang2023osr}, non-exemplar domain bias learning \cite{song2024domainbias}, and Active-DDC \cite{sun2025activeddc}. For IRSTD, CDAR allocates limited replay memory by background complexity and platform difficulty, then selects reliable samples by detection scores.

RobustNet \cite{choi2021robustnet} selects channel relations for decorrelation based on covariance variations between original and photometrically augmented images, while InMedicalReplay \cite{li2023cardiac} compares current and generated old-domain images with shared segmentation content. In contrast, T-DVCD selects unstable channel relations based on variations among platform-wise mean covariances of current data and real replay samples retained by CDAR. Since these relations may also contain sparse target cues, STRS reduces decorrelation penalties on potentially target-sensitive channel pairs based on local peak responses.
\subsection{Infrared Small Target Detection across Domains}
\label{sec:IRSTD_across_Domains}

Infrared Small Target Detection (IRSTD)  methods enhance weak-target features through contextual modeling, multi-scale fusion, and shape-sensitive learning, including ISNet \cite{zhang2022isnet}, DNA-Net \cite{li2023dnanet}, UIU-Net \cite{wu2023uiunet}, and SLS/MSHNet \cite{liu2024sls}. IRSAM \cite{zhang2024irsam} and SAIST \cite{zhang2025saist} further introduce foundation-model priors.

WideIRSTD studies variations in spectral bands, resolutions, and observation platforms \cite{li2025limitirstd}; AuxDet exploits platform and sensor metadata \cite{shi2025auxdet}; and RealScene-ISTD improves generalization to unseen scenes \cite{lu2025generalizable}. For multi-frame detection, CoMoE models shared and domain-specific knowledge \cite{duan2026comoe}, while Loddis reduces interference among auxiliary domains \cite{chen2026loddis}. These studies address cross-domain variations but do not explicitly tackle sequential platform shifts with limited historical data, as studied in CP-DIL.

\section{Methodology}
\label{sec:method}

\subsection{Overall Architecture}
\label{sec:overall_architecture}

\paragraph{Problem Definition.}
Let a sequence of infrared small-target detection data comprise $T$ domains, denoted by $\{\mathcal{D}_1,\mathcal{D}_2,\ldots,\mathcal{D}_T\}$. The dataset of domain $t$ is
\begin{equation}
    \mathcal{D}_t=\{(x_j^t,y_j^t)\}_{j=1}^{N_t}
    \label{eq:domain_definition}
\end{equation}
where $x_j^t$ is an infrared image and $y_j^t$ is its pixel-level small-target annotation. Each domain represents an observation platform or imaging environment, such as a land-, space-, or air-based platform.
At incremental stage $t$, the learner can access only the current-domain data $\mathcal{D}_t$ and a capacity-limited replay memory $\mathcal{M}_{t-1}$; the complete historical data $\mathcal{D}_{1:t-1}$ are unavailable. Let $f_{\theta_t}$ be the model after stage $t$. The objective is to adapt to $\mathcal{D}_t$ while retaining detection performance over all observed domains $\mathcal{D}_{1:t}$.

\begin{figure*}[t]
    \centering
    \includegraphics[width=\textwidth]{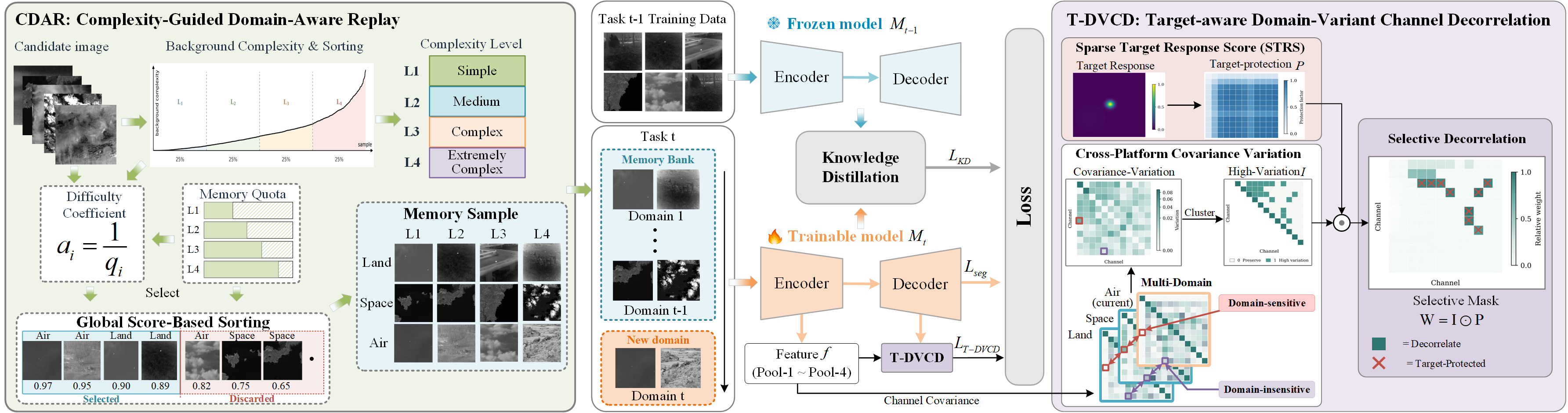}
    \caption{Overview of CP-DVCD. CDAR preserves representative samples from difficult backgrounds and domains for replay and knowledge distillation. T-DVCD selectively decorrelates cross-platform channel relations while protecting target-sensitive responses, balancing historical knowledge retention and new-domain adaptation.}
    \label{fig:method}
\end{figure*}

\paragraph{Overview.}
Our proposed Cross-Platform Domain-Variant Channel Decorrelation (CP-DVCD) framework addresses cross-platform domain-incremental IRSTD by jointly mitigating historical knowledge loss and platform-induced feature shifts. As illustrated in Fig.~\ref{fig:method}, CP-DVCD consists of Complexity-Guided Domain-Aware Replay (CDAR) and Target-Aware Domain-Variant Channel Decorrelation (T-DVCD).

At stage $t>1$, mini-batches $\mathcal{B}_t$ and $\mathcal{B}_m$ are sampled from $\mathcal{D}_t$ and $\mathcal{M}_{t-1}$, respectively. Replay samples are randomly drawn within each complexity level in proportion to its memory share, without enforcing domain-balanced mini-batches. The current batch contributes to the detection loss, while predictions from the frozen previous model $f_{\theta_{t-1}}$ guide distillation on replay samples. Student features from both batches provide cross-platform statistics for T-DVCD. After each stage, CDAR updates $\mathcal{M}_t$ using current and stored samples. Domain labels are used only during training.

\subsection{Complexity-Guided Domain-Aware Replay}
\label{sec:cdar}

Experience replay mitigates catastrophic forgetting by retaining a limited set of historical samples.
In cross-platform IRSTD, however, platforms contain backgrounds of different complexity, and small targets are particularly vulnerable to clutter-induced false alarms and missed detections. Random memory sampling can omit difficult scenes, while a global ranking can allow samples from strong domains to displace those from weak domains. We therefore propose CDAR, a hierarchical quota-allocation strategy that allocates memory capacity first across background-complexity levels according to detection difficulty and then assigns the capacity within each level according to domain-level difficulty. This design favors representative samples from cluttered scenes and weak domains while retaining reliable exemplars within every group.

For an infrared image $x$, we measure background complexity from its gray-level distribution:
\begin{equation}
    H(x)=-\sum_{s=0}^{255}(s-\bar{s})^2p_s\log(p_s+\epsilon)
    \label{eq:bg_complexity}
\end{equation}
where $p_s$ is the probability of gray level $s$, $\bar{s}$ is the mean gray level, and $\epsilon$ ensures numerical stability.
Unlike conventional entropy, this measure weights each entropy term by the squared deviation from the mean, emphasizing high-contrast intensity variations.

After training stage $t$, we form the candidate pool
\begin{equation}
    \mathcal{P}_t=\mathcal{D}_t\cup\mathcal{M}_{t-1}
    \label{eq:candidate_pool}
\end{equation}
For each current-domain sample $x$, we compute $H(x)$ and obtain its F1 score $q(x)$ using $f_{\theta_t}$. We partition $\mathcal{D}_t$ into $K=4$ equal-frequency levels of relative background complexity based on $H(x)$. Historical samples retain their stored levels and scores. Thus, $\mathcal{P}_t^i=\{x\in\mathcal{P}_t\mid\ell(x)=i\}$, where $\ell(x)$ denotes the complexity level.

The mean detection score of complexity level $i$ is
\begin{equation}
    \bar{q}_i=\frac{1}{|\mathcal{P}_t^i|}
    \sum_{x\in\mathcal{P}_t^i}q(x)
    \label{eq:level_mean_score}
\end{equation}
A lower $\bar{q}_i$ indicates a more difficult level. We define its difficulty coefficient as $a_i=1/(\bar{q}_i+\epsilon)$. Given a total memory capacity $B_{\mathrm{mem}}$, the quota of level $i$ is
\begin{equation}
    B_i=B_{\mathrm{mem}}\frac{a_i}{\sum_{k=1}^{K}a_k}
    \qquad
    \sum_{i=1}^{K}B_i=B_{\mathrm{mem}}
    \label{eq:level_capacity}
\end{equation}
Thus, more difficult complexity levels receive larger replay quotas.

Complexity-level allocation alone can overlook domain imbalance within a level. If samples from all domains compete under one ranking, a weak domain can lose memory slots to a strong domain. CDAR therefore partitions $\mathcal{P}_t^i$ by domain into $\mathcal{P}_t^{i,d}$ and computes
\begin{equation}
    \bar{q}_{i,d}=\frac{1}{|\mathcal{P}_t^{i,d}|}
    \sum_{x\in\mathcal{P}_t^{i,d}}q(x)
    \label{eq:domain_mean_score}
\end{equation}
We define the domain-level difficulty coefficient as $a_{i,d}=1/(\bar{q}_{i,d}+\epsilon)$. Let $\mathcal{S}_i$ denote the domains represented at complexity level $i$. The quota $B_i$ is further allocated as:
\begin{equation}
    B_{i,d}=B_i\frac{a_{i,d}}{\sum_{d'\in\mathcal{S}_i}a_{i,d'}}
    \qquad
    \sum_{d\in\mathcal{S}_i}B_{i,d}=B_i
    \label{eq:domain_capacity}
\end{equation}
We use largest-remainder rounding to obtain integer quotas and redistribute excess slots from undersized buckets to those with remaining candidates.

CDAR retains the top $B_{i,d}$ samples by $q(x)$ in each bucket $(i,d)$ to form $\mathcal{M}_t$ for subsequent replay. Difficulty-based quotas favor challenging groups, while within-bucket selection prioritizes samples with more accurate predictions for distillation.

\subsection{Target-Aware Domain-Variant Channel Decorrelation}
\label{sec:tdvcd}

CDAR provides representative historical samples but does not explicitly constrain platform-induced feature shifts. In cross-platform IRSTD, weak and spatially sparse target responses may be overwhelmed by extensive platform-dependent background activations. T-DVCD therefore models channel relations using platform-wise mean covariances estimated from current and replay samples. Relations exhibiting large cross-platform covariance variations are regarded as potentially unstable candidates rather than purely background interference. Since these relations may also contain discriminative target information, STRS attenuates decorrelation penalties on potentially target-sensitive channel pairs using localized sparse responses.

Current-domain and replay samples are optimized jointly, so each training batch contains feature representations from the current and historical domains. At feature layer $l$, let $f_l^n\in\mathbb{R}^{C_l\times N_l}$ be the representation of sample $n$, where $C_l$ is the number of channels and $N_l=H_lW_l$ is the number of spatial positions.
We standardize each channel using its spatial mean and population standard deviation, yielding $z_l^n=\operatorname{Norm}(f_l^n)$. The sample-level channel covariance of the standardized features is
\begin{equation}
    \Sigma_l^n=\frac{1}{N_l}z_l^n(z_l^n)^{\top}
    \label{eq:sample_cov}
\end{equation}
For every domain $d$ in the batch, the mean channel covariance is
\begin{equation}
    \bar{\Sigma}_l^d=\frac{1}{|\mathcal{B}_d|}
    \sum_{n\in\mathcal{B}_d}\Sigma_l^n
    \label{eq:domain_cov}
\end{equation}
where $\mathcal{B}_d$ is the set of batch samples from domain $d$. Let $\mathcal{S}$ be the set of domains in the batch. We define the cross-domain covariance-variation matrix as:
\begin{equation}
    \begin{aligned}
    \bar{\Sigma}_l&=\frac{1}{|\mathcal{S}|}
    \sum_{d\in\mathcal{S}}\bar{\Sigma}_l^d\\
    V_l&=\frac{1}{|\mathcal{S}|}
    \sum_{d\in\mathcal{S}}
    \left(\bar{\Sigma}_l^d-\bar{\Sigma}_l\right)^{\odot 2}
    \end{aligned}
    \label{eq:cov_variation}
\end{equation}
where $(\cdot)^{\odot 2}$ denotes element-wise squaring. A large $V_l(i,j)$ indicates that the relation between channels $i$ and $j$ varies substantially across platforms.

At each incremental training step, T-DVCD applies one-dimensional $k$-means ($k=3$, at most 25 iterations) to the off-diagonal entries of $V_l$ at each selected feature layer. The cluster with the largest centroid is selected as the high-variation relation set $\mathcal{H}_l$.
Its indicator matrix is
\begin{equation}
    I_l(i,j)=
    \begin{cases}
    1, & V_l(i,j)\in\mathcal{H}_l,\ i\neq j,\\
    0, & \mathrm{otherwise}
    \end{cases}
    \label{eq:indicator}
\end{equation}

Infrared small targets typically produce localized peaks at only a few spatial positions. Directly decorrelating every high-variation relation may therefore remove discriminative target information. We introduce STRS to estimate the localized sparse peak response of each feature channel:
\begin{equation}
    r_l(c)=\operatorname{Norm}_{[0,1]}
    \left(
    \frac{1}{N_b}\sum_{n=1}^{N_b}
    \frac{\max_p|z_l^n(c,p)|}
    {\operatorname{mean}_p|z_l^n(c,p)|+\epsilon}
    \right)
    \label{eq:strs}
\end{equation}
where $N_b$ is the joint batch size and $\operatorname{Norm}_{[0,1]}$ denotes min--max normalization across channels. A larger $r_l(c)$ indicates a stronger sparse response, which may arise from targets or clutter. We define the decorrelation weight as:
\begin{equation}
    P_l(i,j)=\left(1-r_l(i)\right)\left(1-r_l(j)\right)
    \label{eq:preserve_weight}
\end{equation}
If either channel has a strong sparse response, $P_l(i,j)$ decreases and weakens the decorrelation applied to that channel pair.

Combining the high-variation indicator and target-aware decorrelation weight gives the selective decorrelation mask
\begin{equation}
    W_l=I_l\odot P_l
    \label{eq:tdvcd_mask}
\end{equation}
The T-DVCD loss at feature layer $l$ is
\begin{equation}
    \mathcal{L}_{\mathrm{T\text{-}DVCD}}^l
    =\frac{1}{N_b}\sum_{n=1}^{N_b}
    \frac{\|W_l\odot\Sigma_l^n\|_1}
    {\max(\|W_l\|_1,\epsilon)}
    \label{eq:tdvcd_layer}
\end{equation}
This loss decorrelates channel relations that vary substantially across domains and involve channels with weak target-sensitive responses, thereby reducing reliance on unstable feature associations. For the encoder-layer set $\mathcal{E}$, the multi-layer T-DVCD loss is
\begin{equation}
    \mathcal{L}_{\mathrm{T\text{-}DVCD}}
    =\frac{1}{|\mathcal{E}|}
    \sum_{l\in\mathcal{E}}
    \mathcal{L}_{\mathrm{T\text{-}DVCD}}^l
    \label{eq:tdvcd_total}
\end{equation}
We use the encoder features after each backbone downsampling stage to constrain domain-variant relations at multiple scales.

\paragraph{Overall Objective.}
For current-domain samples, we use a Soft-IoU segmentation loss $\mathcal{L}_{\mathrm{seg}}$ to learn the new-domain detection task. For replay samples, the frozen previous model $f_{\theta_{t-1}}$ serves as the teacher and constrains the current model to preserve old-domain predictions:
\begin{equation}
    \mathcal{L}_{\mathrm{KD}}
    =\frac{1}{|\mathcal{B}_m|}
    \sum_{x\in\mathcal{B}_m}
    \left\|f_{\theta_t}(x)-f_{\theta_{t-1}}(x)\right\|_2^2
    \label{eq:kd_loss}
\end{equation}
where $f_{\theta_t}(x)$ and $f_{\theta_{t-1}}(x)$ denote the student and teacher logits before sigmoid activation, respectively. The complete training objective is
\begin{equation}
    \mathcal{L}
    =\mathcal{L}_{\mathrm{seg}}
    +\lambda_{\mathrm{KD}}\mathcal{L}_{\mathrm{KD}}
    +\lambda_{\mathrm{D}}\mathcal{L}_{\mathrm{T\text{-}DVCD}}
    \label{eq:total_loss}
\end{equation}
where $\lambda_{\mathrm{KD}}$ and $\lambda_{\mathrm{D}}$ control distillation and feature regularization, respectively. Since $\mathcal{M}_0=\varnothing$, only $\mathcal{L}_{\mathrm{seg}}$ is used at the first stage. All three losses are applied from the second stage onward, and CDAR updates the replay memory after each stage.

\section{Experiments}
\label{sec:experiments}

\subsection{Experimental Setup}
\label{sec:experimental_setup}

\paragraph{Datasets and protocol.}
We construct IRSTD-CP by selecting target-positive images according to the platform annotations of WideIRSTD \cite{li2025limitirstd}. Each platform contains fixed, mutually disjoint splits of 1,000 training, 140 validation, and 290 test images, yielding 4,290 images in total. Land and Air images are acquired in LWIR, whereas Space images are predominantly NIR. The median foreground area ratio is $0.00763\%$ for Space, compared with $0.0211\%$ for Land and $0.0578\%$ for Air. After each incremental stage, we evaluate all observed domains and the next unseen domain, if available, to measure retention and forward transfer. Detailed dataset statistics are provided in the supplementary material.

\paragraph{Implementation Details and Evaluation Metrics.}

For fair comparison, all methods use DNA-Net~\cite{li2023dnanet} with a ResNet-18 backbone and share and data splits. We train each model for 200 epochs per domain on $256\times256$ crops using Adagrad with an initial learning rate of 0.05. The current and replay batch sizes are both 16, and the default replay capacity is 500 images. CP-DVCD uses Pool-1 through Pool-4 with equal weights, $k=3$ for $k$-means, $\lambda_{\mathrm{KD}}=0.1$, and $\lambda_{\mathrm{D}}=1$.
The loss weights and encoder layers are fixed across all evaluated domain orders.
We report target-level $P_d$ and F1 and pixel-level $F_a$ for detection performance~\cite{ni2025p2p,ni2026rethink}. Continual learning is evaluated using Avg.F1, FOR, BWT, and FWT, all computed from target-level F1 scores~\cite{lopezpaz2017gem,diaz2018metrics}. Avg.F1 averages the final F1 scores across domains, whereas joint-test F1 pools detection counts over all test images without platform labels.
Detailed metric definitions and settings are provided in the supplementary material.

\subsection{Comparison with State-of-the-Art Methods}
\label{sec:main_results}
\paragraph{Quantitative Analysis}

\begin{table*}[t]
    \centering
    \small
    \setlength{\tabcolsep}{1.4pt}
    \renewcommand{\arraystretch}{1.12}

    \begin{tabular}{@{}l*{12}{c}@{}}
        \toprule
        \multirow{2}{*}{\textbf{Method}}
        & \multicolumn{2}{c}{\textbf{Land-based}}
        & \multicolumn{2}{c}{\textbf{Space-based}}
        & \multicolumn{2}{c}{\textbf{Air-based}}
        & \multicolumn{4}{c}{\textbf{Continual Metrics}}
        & \multicolumn{2}{c}{\textbf{Joint Test}} \\
        \cmidrule(lr){2-3}
        \cmidrule(lr){4-5}
        \cmidrule(lr){6-7}
        \cmidrule(lr){8-11}
        \cmidrule(lr){12-13}

        & $P_d\uparrow/F_a\downarrow$
        & F1$\uparrow$
        & $P_d\uparrow/F_a\downarrow$
        & F1$\uparrow$
        & $P_d\uparrow/F_a\downarrow$
        & F1$\uparrow$
        & Avg.$\uparrow$
        & FOR$\downarrow$
        & BWT$\uparrow$
        & FWT$\uparrow$
        & $P_d\uparrow/F_a\downarrow$
        & F1$\uparrow$ \\
        \midrule

        Joint Training$^{\dagger}$
        & 89.55/5.61 & 83.72
        & 54.70/5.54 & 57.41
        & 98.18/1.37 & 96.92
        & 79.35 & 1.56 & 0.97 & 57.83
        & 64.61/5.34 & 66.24 \\

        Fine-tune
        & 62.69/4.61 & 57.01
        & 21.18/3.79 & 28.55
        & 98.44/\textbf{2.02} & \textbf{95.95}
        & 60.50 & 24.35 & -24.35 & 43.20
        & 36.14/3.84 & 43.88 \\

        EWC (2017)
        & 74.63/5.73 & 61.16
        & 26.49/2.66 & 31.87
        & 97.14/4.35 & 94.21
        & 62.41 & 23.10 & -23.10 & 40.20
        & 41.48/3.27 & 45.77 \\

        ABR (2023)
        & 82.59/218.53 & 5.59
        & 52.59/127.06 & 13.20
        & \textbf{98.96}/33.98 & 69.08
        & 29.29 & 39.71 & -39.71 & 14.98
        & 62.22/138.03 & 12.28 \\

        InMedicalReplay (2023)
        & 57.21/\textbf{2.28} & 61.99
        & 18.64/\textbf{2.08} & 25.65
        & 65.45/6.35 & 70.00
        & 52.55 & 16.86 & -16.86 & 33.72
        & 29.44/\textbf{2.33} & 37.85 \\

        DAA-ICE (2025)
        & 58.46/4.31 & 48.06
        & 46.51/11.75 & 30.76
        & 98.44/6.89 & 94.99
        & 57.93 & 28.77 & -28.77 & 5.86
        & 54.49/10.23 & 38.52 \\

        GSMF-RS-DIL (2024)
        & 84.58/7.47 & 63.26
        & 37.06/16.62 & 26.39
        & 97.66/7.26 & 90.60
        & 60.08 & 20.15 & -20.15 & 38.36
        & 50.72/14.57 & 37.44 \\

        Active-DDC (2025)
        & 87.06/3.60 & 71.87
        & 49.74/5.37 & 43.86
        & 94.55/3.15 & 91.46
        & 69.06 & 6.08 & -6.08 & \textbf{52.36}
        & 59.90/4.62 & 55.27 \\

        \midrule

        \textbf{CP-DVCD}
        & \textbf{88.06}/3.78 & \textbf{80.64}
        & \textbf{58.15}/6.68 & \textbf{53.20}
        & 97.14/2.94 & 95.29
        & \textbf{76.37} & \textbf{3.88}
        & \textbf{-3.21} & 51.50
        & \textbf{66.86}/5.99 & \textbf{61.68} \\

        \bottomrule
    \end{tabular}

    \caption{
        Platform-wise detection results, continual-learning metrics,
        and joint-test performance under the domain order
        $\mathrm{Land}\!\rightarrow\!\mathrm{Space}
        \!\rightarrow\!\mathrm{Air}$.
        $F_a$ is reported in units of $10^{-5}$.
        $\dagger$ denotes the offline upper bound with access to
        all domain training data.
    }
    \label{tab:merged_main_results}
\end{table*}

Table~\ref{tab:merged_main_results} reports the results under the $\mathrm{Land}\!\rightarrow\!\mathrm{Space}\!\rightarrow\!\mathrm{Air}$ order. Fine-tuning performs well on the last Air domain, but its Land and Space F1 scores drop to $57.01\%$ and $28.55\%$, respectively, showing a last-domain bias. In contrast, CP-DVCD achieves $53.20\%$ F1 on the challenging Space domain, outperforming Active-DDC by $9.34$ points and remaining only $4.21$ points below offline Joint Training. This highlights the Land-to-Space domain gap and shows that CP-DVCD can adapt to the new platform while preserving previously learned knowledge. Compared with Active-DDC, CP-DVCD reduces FOR by $2.20$ percentage points and improves BWT by $2.87$ percentage points. Although its FWT is slightly lower, CP-DVCD provides better final retention and cross-platform performance. InMedicalReplay achieves a low $F_a$ on the Space domain, but its low $P_d$ and F1 indicate overly conservative predictions. Overall, CP-DVCD achieves a favorable balance between detection and false alarms while approaching the offline upper bound.

\begin{figure}[!t]
    \centering
    \includegraphics[width=\columnwidth]{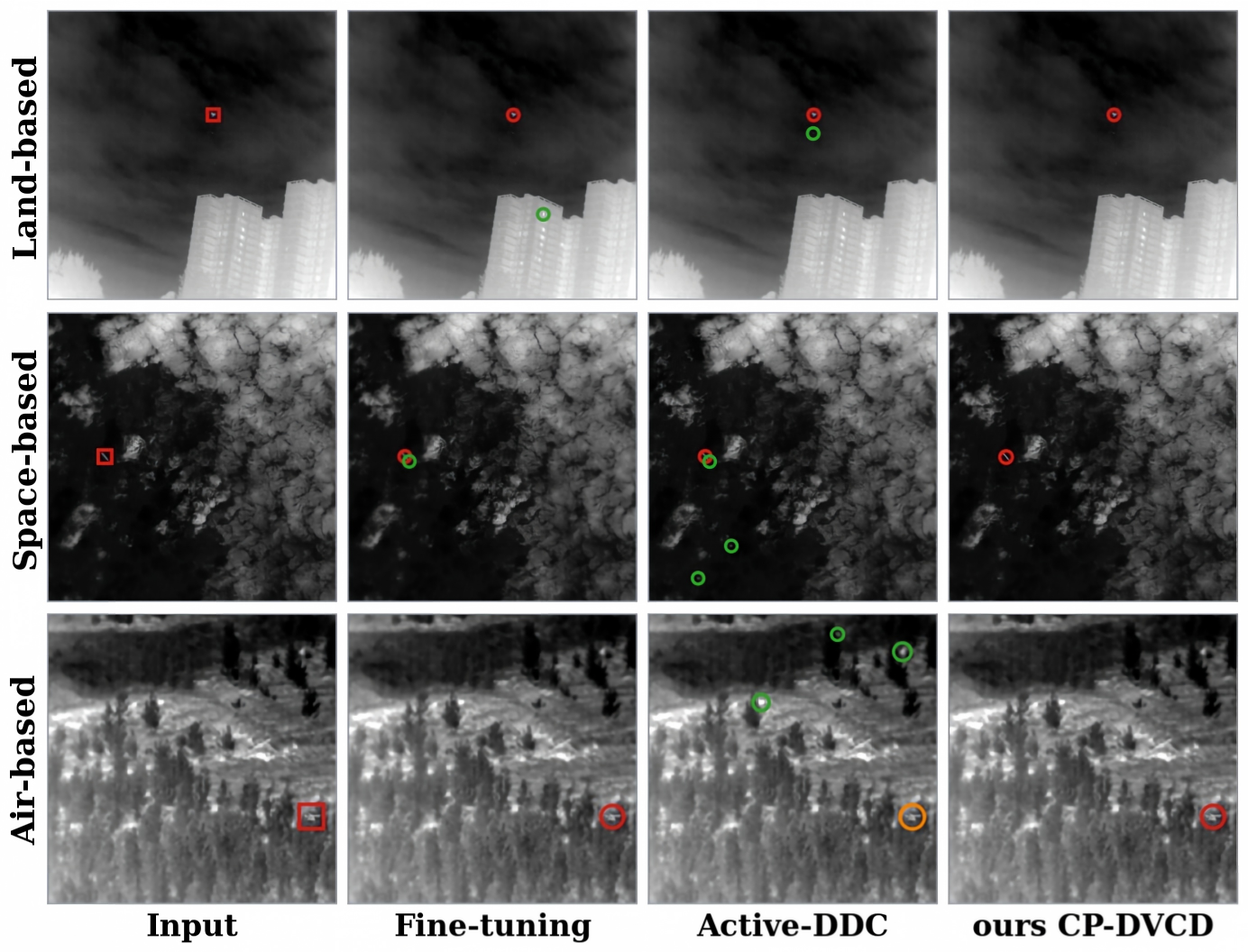}
    \caption{Qualitative comparison of CP-DVCD from the Land-, Space-, and Air-based domains. Red boxes denote ground-truth targets; red, green, and orange circles indicate true positives, false positives, and false negatives, respectively.}
    \label{fig:qualitative_comparison}
\end{figure}

\paragraph{Qualitative Analysis.}
As shown in Fig.~\ref{fig:qualitative_comparison}, Fine-tuning produces background-induced false positives in the historical land- and space-based domains, revealing substantial forgetting after adaptation to the air-based domain. Active-DDC alleviates part of this degradation but still introduces false alarms in previous domains and misses the target in the newly learned air-based domain. In contrast, CP-DVCD correctly localizes all annotated targets without additional false positives in these examples. These observations suggest that CP-DVCD better suppresses platform-specific background interference while preserving target-discriminative knowledge, thereby achieving a more favorable balance between historical-domain retention and new-domain adaptation.

\paragraph{Robustness to Domain Orders}
\label{sec:sequence_ablation}

\begin{table}[t]
    \centering
    \small
    \setlength{\tabcolsep}{0.75pt}

    \begin{tabular}{@{}lcccccccc@{}}
        \toprule
        \multicolumn{9}{c}{
        \textbf{Sequence I: Land-based $\rightarrow$ Space-based $\rightarrow$ Air-based}
        } \\
        \midrule
        Method & Land & Space & Air
        & \shortstack{Avg.$\uparrow$}
        & \shortstack{FOR$\downarrow$}
        & \shortstack{BWT$\uparrow$}
        & \shortstack{FWT$\uparrow$}
        & \shortstack{JT$\uparrow$} \\
        \midrule
        Joint Training & 83.72 & 57.41 & 96.92 & 79.35 & 1.56 & 0.97 & 57.83 & 66.24 \\
        Fine-tuning & 57.01 & 28.55 & \textbf{95.95} & 60.50 & 24.35 & -24.35 & 43.20 & 43.88 \\
        Active-DDC & 71.87 & 43.86 & 91.46 & 69.06 & 6.08 & -6.08 & \textbf{52.36} & 55.27 \\
        \textbf{CP-DVCD} & \textbf{80.64} & \textbf{53.20} & 95.29
        & \textbf{76.37} & \textbf{3.88} & \textbf{-3.21} & 51.50 & \textbf{61.68} \\
        \midrule
        \multicolumn{9}{c}{
        \textbf{Sequence II: Space-based $\rightarrow$ Air-based $\rightarrow$ Land-based}
        } \\
        \midrule
        Method & Space & Air & Land
        & \shortstack{Avg.$\uparrow$}
        & \shortstack{FOR$\downarrow$}
        & \shortstack{BWT$\uparrow$}
        & \shortstack{FWT$\uparrow$}
        & \shortstack{JT$\uparrow$} \\
        \midrule
        Fine-tuning & 36.29 & 80.60 & \textbf{81.55} & 66.15 & 19.81 & -19.81 & 40.64 & 48.86 \\
        Active-DDC & 46.72 & 80.33 & 76.61 & 67.89 & \textbf{9.09} & \textbf{-9.09} & 42.00 & 55.77 \\
        \textbf{CP-DVCD} & \textbf{49.65} & \textbf{85.64} & 71.64
        & \textbf{68.98} & 9.13 & -9.13
        & \textbf{49.42} & \textbf{56.39} \\
        \midrule
        \multicolumn{9}{c}{
        \textbf{Sequence III: Air-based $\rightarrow$ Land-based $\rightarrow$ Space-based}
        } \\
        \midrule
        Method & Air & Land & Space
        & \shortstack{Avg.$\uparrow$}
        & \shortstack{FOR$\downarrow$}
        & \shortstack{BWT$\uparrow$}
        & \shortstack{FWT$\uparrow$}
        & \shortstack{JT$\uparrow$} \\
        \midrule
        Fine-tuning & 24.26 & 24.69 & 59.50 & 36.15 & 61.91 & -61.91 & 45.99 & 45.67 \\
        Active-DDC & 87.77 & 67.73 & 48.89 & 68.13 & 6.51 & -6.51 & 44.66 & 56.00 \\
        \textbf{CP-DVCD} & \textbf{89.72} & \textbf{74.04} & \textbf{60.91}
        & \textbf{74.89} & \textbf{2.68} & \textbf{-2.68}
        & \textbf{50.41} & \textbf{65.95} \\
        \bottomrule
    \end{tabular}

    \caption{Performance under three domain orders. Joint Training is reported as the offline upper bound. Bold denotes the best
    continual-learning result within each sequence.}
    \label{tab:different_domain_sequences}
\end{table}

Table~\ref{tab:different_domain_sequences} evaluates three cyclic orders so that each platform serves as the initial domain once. Changing the order affects both new-domain adaptation and old-domain retention because the platform shifts are asymmetric. With Space in the middle (Sequence I), CP-DVCD improves Space while retaining Land and reaches $76.37\%$ Avg.F1. With Space first (Sequence II), CP-DVCD retains the highest Space F1 after subsequently learning Air and Land. With Space last (Sequence III), fine-tuning forgets severely, whereas CP-DVCD reaches $74.89\%$ Avg.F1 and reduces FOR to $2.68\%$. These results show that CP-DVCD remains effective across different platform arrival orders.

\subsection{Ablation Studies}
\label{sec:ablation}

\paragraph{Module Ablation}
\label{sec:module_ablation}
\begin{table}[t]
    \centering
    \small
    \renewcommand{\arraystretch}{1.08}

    \begin{tabular*}{\columnwidth}{
        @{\extracolsep{\fill}}
        c c c c c c c
        @{}
    }
        \toprule
        KD & T-DVCD & STRS
        & Avg. $\uparrow$
        & FOR $\downarrow$
        & BWT $\uparrow$
        & FWT $\uparrow$ \\
        \midrule

        \checkmark &            &
        & 70.73 & 11.40 & -9.11 & 51.66 \\

                   & \checkmark &
        & 62.30 & 23.26 & -23.26 & 28.93 \\

                   & \checkmark & \checkmark
        & 60.60 & 9.47 & -9.47 & \textbf{61.42} \\

        \checkmark & \checkmark &
        & 71.64 & 6.54 & -5.44 & 49.17 \\

        \checkmark & \checkmark & \checkmark
        & \textbf{76.37}
        & \textbf{3.88}
        & \textbf{-3.21}
        & 51.50 \\

        \bottomrule
    \end{tabular*}

    \captionsetup{
        justification=raggedright,
        singlelinecheck=false
    }
    \caption{Module ablation.}
    \label{tab:module_ablation}
\end{table}

We ablate KD, T-DVCD, and STRS under the same training configuration and memory budget. As shown in Table~\ref{tab:module_ablation}, KD helps preserve historical predictions, but cannot fully address platform-induced feature shifts, while incorporating T-DVCD further reduces forgetting by regularizing platform-dependent channel relations.
Without KD, adding STRS to T-DVCD reduces FOR from $23.26\%$ to $9.47\%$ and improves forward transfer, although Avg.F1 decreases slightly. This suggests that protecting sparse responses can facilitate knowledge transfer across platforms.
With KD enabled, the full model with STRS outperforms its counterpart without STRS, with Avg.F1 increasing from $71.64\%$ to $76.37\%$ and FOR decreasing from $6.54\%$ to $3.88\%$. These results support the use of STRS to mitigate excessive decorrelation of potentially target-related features.

\paragraph{Effectiveness of Target-Aware Domain-Variant Decorrelation.}
\begin{figure}[t]
    \centering
    \includegraphics[width=\columnwidth]{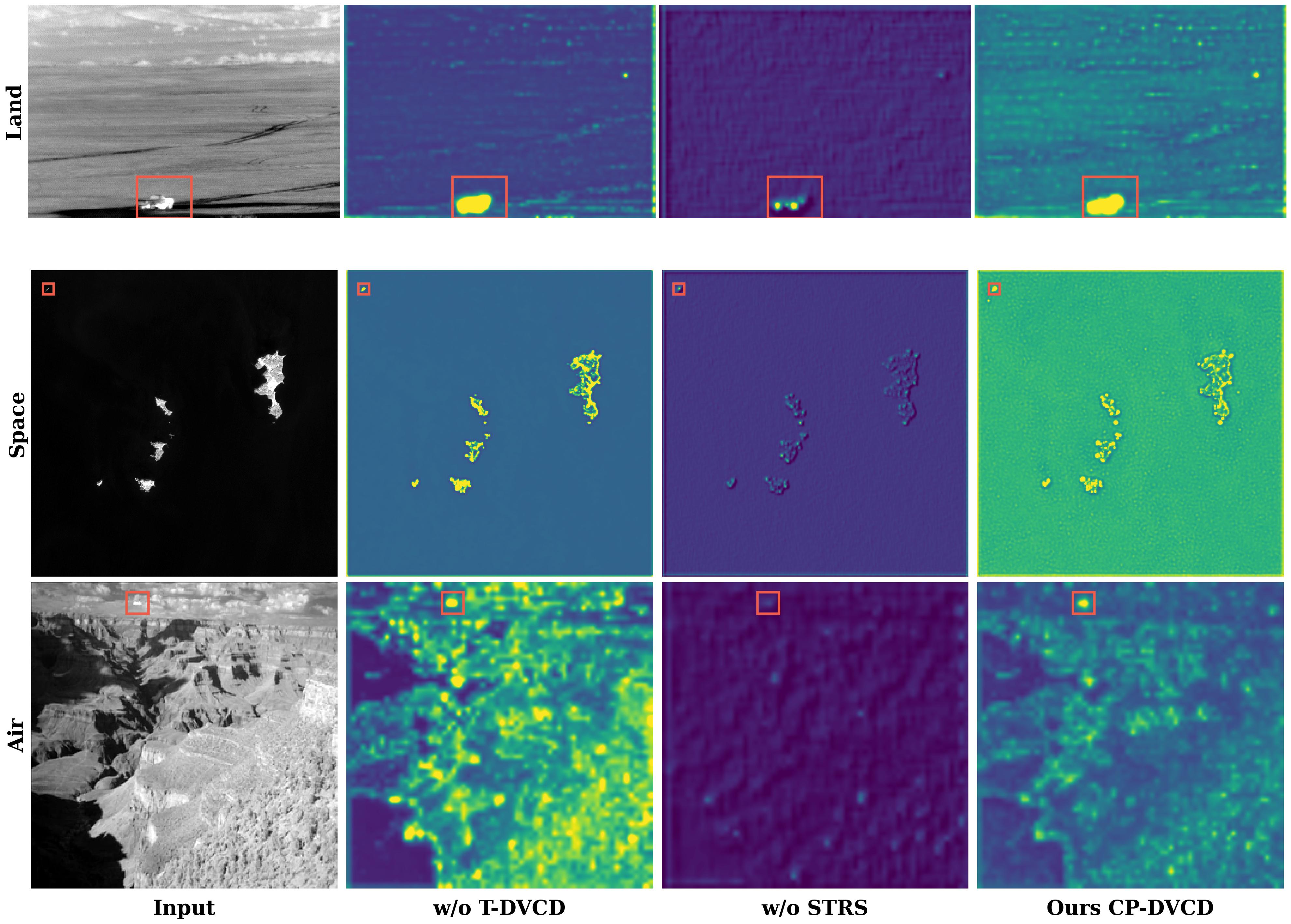}
    \caption{Feature heatmap comparisons of w/o T-DVCD, w/o STRS, and Ours across three observation platforms. Red boxes indicate the ground-truth target regions; brighter colors indicate stronger aggregated feature activation.}
    \label{fig:T-DVCD-effective}
\end{figure}
Figure~\ref{fig:T-DVCD-effective} qualitatively demonstrates the complementary
roles of T-DVCD and STRS. Without T-DVCD, feature activations remain strongly
coupled with platform-specific clutter, such as horizontal patterns in the
land-based scene and terrain structures in the air-based scene. Removing STRS
reduces background responses but also weakens or fragments target activations,
indicating over-regularization of sparse target features. In contrast, the
full CP-DVCD suppresses domain-variant background responses while preserving
compact target-centered activations. This confirms that T-DVCD reduces
platform-dependent channel correlations, whereas STRS protects
target-sensitive features.

\paragraph{Replay Strategy and CDAR Ablation}
\label{sec:replay_ablation}

\begin{table}[t]
    \centering
    \small
    \setlength{\tabcolsep}{2pt}
    \renewcommand{\arraystretch}{1.05}
    \begin{tabular}{@{}lcccccccc@{}}
        \toprule
        Method
        & \shortstack{Land}
        & \shortstack{Space}
        & \shortstack{Air}
        & \shortstack{Avg.$\uparrow$}
        & \shortstack{FOR$\downarrow$}
        & \shortstack{BWT$\uparrow$}
        & \shortstack{FWT$\uparrow$}
        & \shortstack{JT$\uparrow$} \\
        \midrule
        Random & 71.47 & 34.06 & 88.13 & 64.55 & 6.30 & -6.30 & \textbf{53.95} & 42.98 \\
        Sort & 75.98 & 27.01 & 76.52 & 59.84 & 6.08 & -6.08 & 49.76 & 39.81 \\
        ALER & 55.90 & 2.87 & 63.22 & 40.67 & 21.99 & -21.99 & 49.10 & 21.77 \\
        ABR & 75.75 & 33.98 & \textbf{92.81} & 67.51 & 3.19 & -3.19 & 47.18 & 48.00 \\
        OSR & 28.89 & 15.39 & 84.99 & 43.09 & 37.27 & -37.27 & 41.20 & 21.58 \\
        \midrule
        \textbf{CDAR} & \textbf{77.05} & \textbf{40.99} & 85.04
        & \textbf{67.69} & \textbf{2.61} & \textbf{-2.61} & 50.38 & \textbf{50.34} \\
        \bottomrule
    \end{tabular}
    \caption{Comparison of replay strategies under Sequence I using DNA-Net, 200 epochs per domain, a 500-image memory budget, $\lambda_{\mathrm{KD}}=1$, and disabled T-DVCD.  Only the selection rule varies.}
    \label{tab:replay_ablation}
\end{table}
Table~\ref{tab:replay_ablation} compares replay strategies under a unified KD-based training configuration. ALER is the replay selection strategy of Active-DDC. Sort ranks candidates by descending pixel-level F1.
Random sampling and score-based sorting maintain relatively high F1 on Land but struggle on Space, while ALER and OSR exhibit greater forgetting. These results highlight the difficulty of preserving historical knowledge across platforms with sparse targets and complex backgrounds. By considering both background complexity and domain difficulty, CDAR achieves the highest F1 on both historical domains and the lowest FOR ($2.61\%$).
Although ABR performs better on Air, CDAR better preserves detection performance on Space, the most challenging platform. Moreover, CDAR achieves the highest joint-test F1 ($50.34\%$), demonstrating the effectiveness of complexity-guided, domain-aware replay for mixed-platform infrared small-target detection.

\paragraph{Analysis of Domain-Variant Feature Channel Decorrelation}
\begin{table}[t]
    \centering
    {
    \small
    \setlength{\tabcolsep}{2.6pt}
    \renewcommand{\arraystretch}{1.03}
    \begin{tabular}{@{}lcccccccc@{}}
        \toprule
        Layer
        & Land
        & Space
        & Air
        & Avg.$\uparrow$
        & FOR$\downarrow$
        & BWT$\uparrow$
        & FWT$\uparrow$
        & JT$\uparrow$ \\
        \midrule
        Pool-1 & 75.57 & 45.57 & \textbf{96.39} & 72.51 & 9.13 & -7.60 & \textbf{52.97} & 54.66 \\

        Pool-2 & 70.22 & 51.71 & 95.43 & 72.45 & 5.96 & -5.96 & 52.17 & 59.16 \\

        Pool-3 & 74.60 & 40.86 & 94.58 & 70.01 & 10.59 & -9.52 & 52.08 & 49.91 \\

        Pool-4 & 77.19 & 47.41 & 65.16 & 63.25 & 7.41 & -7.41 & 50.67 & 53.80 \\

        All
        & \textbf{80.64}
        & \textbf{53.20}
        & 95.29
        & \textbf{76.37}
        & \textbf{3.88}
        & \textbf{-3.21}
        & 51.50
        & \textbf{61.68} \\
        \bottomrule
    \end{tabular}
    }
    \caption{Layer ablation of T-DVCD. Pool-$i$ denotes the encoder feature after the $i$-th max-pooling layer. All metrics are reported as percentages.}
    \label{tab:layer_ablation}
\end{table}
As shown in Table~\ref{tab:layer_ablation}, we investigate the effect of applying T-DVCD at different encoder stages. Shallow-stage decorrelation performs better than deep-stage variants, as repeated downsampling weakens the responses of spatially sparse targets. Pool-1 favors Air-domain performance and forward transfer, whereas Pool-2 provides better retention and joint-test results. Applying T-DVCD to all stages achieves the best overall balance, indicating that domain-variant relations across different feature scales are complementary. Therefore, the multi-layer setting is adopted in the final model.

\section{Conclusion}
\label{sec:Conclusion}
In this work, we introduced the IRSTD-CP benchmark and proposed CP-DVCD for cross-platform domain-incremental infrared small target detection. CDAR preserves representative historical samples by considering background complexity and domain difficulty, while T-DVCD reduces reliance on platform-dependent channel relations and protects potentially target-sensitive responses through STRS.
Experiments across three cyclic domain orders demonstrate that CP-DVCD effectively mitigates catastrophic forgetting and improves overall detection performance in mixed-platform scenarios. The current evaluation is limited to one detector, three cyclic platform orders, and a restricted set of baselines in alternative settings.
Future work will explore the generalization of CP-DVCD across different detector architectures and more diverse platform sequences.

\section*{Acknowledgments}
This work was supported by the National Natural Science Foundation of China under Grants 62501618, 62505266, and 42501589.

% Main-paper references, typeset with the AAAI bibliography style.
\FloatBarrier

\clearpage
% Supplementary material. Compile from main.tex.
\setcounter{table}{0}
\setcounter{equation}{0}
\setcounter{figure}{0}
\setcounter{section}{0}
\renewcommand{\thetable}{S\arabic{table}}
\renewcommand{\theequation}{S\arabic{equation}}
\renewcommand{\thefigure}{S\arabic{figure}}

\pdfoutline goto page \thepage\space {/Fit} {Supplementary Material}
% Retain the title block of the standalone supplement.
\twocolumn[%
  \vbox to \titlebox{%
    \renewcommand{\thefootnote}{\fnsymbol{footnote}}
    \hsize\textwidth
    \linewidth\hsize
    \centering
    \vskip 0.625in minus 0.125in
    {\LARGE\bfseries \PaperTitle\par}
    \vskip 0.1in plus 0.5fil minus 0.05in
    {\Large\textbf{%
    Yuji Wang, Ruojing Li, Xiangqian Liu, Rixiang Ni, Zhengxing Long\\
    Yan Zhang, Boyang Li\footnotemark[1], Hao Chang\footnotemark[1]}\\}%
    \vskip .2em plus 0.25fil
    {\normalsize \PaperAffiliation\\}%
    \vskip 1em plus 2fil
  }%
]
\begingroup
\renewcommand{\thefootnote}{\fnsymbol{footnote}}
\footnotetext[1]{Corresponding author.}
\endgroup

\begin{center}
    \large\bfseries Supplementary Material
\end{center}

\section{Compared Methods}
\label{sec:supp_compared_methods}

Fine-tuning updates the shared detector with the current platform data.
EWC regularizes parameters important to earlier domains \cite{supp-kirkpatrick2017ewc}.
The dense-prediction baselines include InMedicalReplay, which combines
style-oriented replay and feature whitening \cite{supp-li2023cardiac}, GSMF-RS-DIL,
which uses graph-space constraints \cite{supp-huang2024rsdil}, and DAA-ICE, which
was developed for traffic-scene segmentation \cite{supp-liu2025trafficdil}.
For the offline reference in Table~\ref{tab:supp_stage_matrix}, Joint
Training \cite{supp-caruana1997multitask} reinitializes DNA-Net at each
stage and pools all training data observed so far. With a fixed number
of epochs, the number of updates per epoch grows with the pooled
training set.

\paragraph{Adaptation to dense prediction.}
We adapt Active-DDC to DNA-Net by distilling the prediction map
and applying foreground-weighted feature distillation at multiple scales
\cite{supp-sun2025activeddc}. The logit and feature terms are weighted by 0.5
and 1.0, respectively. Foreground weights use the replay masks and
teacher responses. The adapter operates on spatial feature maps, replacing
DETR-specific query operations. ABR crops boxes around connected components
of the target masks, updates the masks during replay composition, and
retains Mixup, Mosaic, and foreground-attentive spatial distillation
\cite{supp-liu2023abr}. Our adaptation of OSR stores one exemplar per
historical domain. It combines target patches with their masks and
distills the previous model's outputs and features using
foreground-weighted \(L_1\) losses \cite{supp-yang2023osr}.

The main comparison evaluates Active-DDC with both selection and
distillation. The replay ablation compares selection rules under a
shared knowledge distillation (KD) objective. ALER denotes the
Active-DDC selector \cite{supp-sun2025activeddc}. The ABR and OSR variants
select whole images, prioritizing foreground targets for ABR and
retaining one representative image per historical domain for OSR.

\paragraph{Comparison scope.}
The incremental comparisons share DNA-Net, a ResNet-18 backbone,
data splits, and epochs per domain. The default replay budget is 500
images. EWC stores parameter information and OSR retains one exemplar
per historical domain. We could not verify that all methods received
the same validation-based tuning budget.

\section{Protocol and Sensitivity Studies}
\label{sec:supp_ablation}

\subsection{Platform and Dataset-ID Protocols}
\label{sec:domain_definition_ablation}

Platform DIL follows Land, Space, and Air. Dataset-ID DIL follows
IRDST, NUDT-SIRST, NUDT-MIRSDT, IRSTD-1K, and SIRST-V2. Both
protocols use DNA-Net, 200 epochs per stage, and a 500-image replay
budget. They differ in domain definition, stage count, and data volume.

\begin{table}[t]
    \centering
    \small
    \setlength{\tabcolsep}{2.5pt}
    \begin{tabular}{@{}llcccc@{}}
        \toprule
        \shortstack[l]{Domain\\definition} & Method
        & \shortstack{Avg.F1 $\uparrow$}
        & \shortstack{FOR $\downarrow$}
        & \shortstack{BWT $\uparrow$}
        & \shortstack{FWT $\uparrow$} \\
        \midrule
        \multirow{3}{*}{Platform DIL}
        & Fine-tuning & 60.50 & 24.35 & $-24.35$ & 43.20 \\
        & Active-DDC & 69.06 & 6.08 & $-6.08$ & \textbf{52.36} \\
        & Ours & \textbf{76.37} & \textbf{3.88}
        & \textbf{-3.21} & 51.50 \\
        \midrule
        \multirow{3}{*}{Dataset-ID DIL}
        & Fine-tuning & \textbf{62.26} & 17.82 & $-17.82$ & 35.06 \\
        & Active-DDC & 61.85 & 9.72 & \textbf{-4.60} & 35.08 \\
        & Ours & 57.74 & \textbf{8.48} & $-7.49$ & \textbf{39.31} \\
        \bottomrule
    \end{tabular}
    \caption{Comparison of platform-based and dataset-source domain
    definitions. All continual-learning metrics are reported as percentages.
    Bold denotes the best result under each domain definition.}
    \label{tab:domain_definition}
\end{table}

CP-DVCD reaches \(76.37\%\) Avg.F1 on Platform DIL, \(7.31\) percentage
points above Active-DDC, with \(2.20\) points lower FOR. On Dataset-ID DIL,
CP-DVCD has the lowest FOR and highest FWT among the three reported
methods. Fine-tuning has the highest Avg.F1, and Active-DDC has the
highest BWT. In this order, CP-DVCD reaches \(31.33\%\) on SIRST-V2,
compared with \(19.92\%\) for Fine-tuning and \(22.74\%\) for Active-DDC,
but its final F1 is lower than both baselines on the first three
datasets. The Dataset-ID comparison covers two baselines and is
specific to this five-dataset sequence.

\subsection{Loss Weights and Layer Selection}
\label{sec:hyperparameters}

\begin{table*}[t]
    \centering
    \small
    \setlength{\tabcolsep}{3.5pt}
    \begin{tabular}{@{}ccccccccccccc@{}}
        \toprule
        \multirow{2}{*}{$\lambda_{\mathrm{KD}}$}
        & \multirow{2}{*}{$\lambda_{\mathrm D}$}
        & \multicolumn{2}{c}{Land}
        & \multicolumn{2}{c}{Space}
        & \multicolumn{2}{c}{Air}
        & \multicolumn{4}{c}{Continual Metrics}
        & \multirow{2}{*}{Joint F1} \\
        \cmidrule(lr){3-4}
        \cmidrule(lr){5-6}
        \cmidrule(lr){7-8}
        \cmidrule(lr){9-12}
        & & $P_d/F_a$ & F1
        & $P_d/F_a$ & F1
        & $P_d/F_a$ & F1
        & Avg.F1 & FOR & BWT & FWT & \\
        \midrule
        0.01 & 0.1
        & 88.81/4.19 & 67.30
        & 58.67/8.31 & 47.90
        & 98.70/0.86 & \textbf{97.06}
        & 70.75 & 8.46 & -8.46 & 51.26
        & 55.35 \\

        0.01 & 1
        & 82.59/3.75 & 72.17
        & 56.38/7.21 & 43.31
        & 97.14/1.37 & 96.27
        & 70.58 & 7.68 & -7.68 & 42.52
        & 52.06 \\

        0.01 & 10
        & 84.58/5.87 & 69.04
        & 61.56/14.00 & 38.86
        & 94.81/5.28 & 89.35
        & 65.75 & 16.23 & -16.23 & 48.76
        & 46.62 \\

        0.1 & 0.1
        & 90.05/3.61 & 73.95
        & 57.85/8.61 & 46.26
        & 97.14/2.62 & 94.92
        & 71.71 & 8.34 & -7.14 & \textbf{53.49}
        & 54.91 \\

        0.1 & $1^{\dagger}$
        & 88.06/3.78 & \textbf{80.64}
        & 58.15/6.68 & \textbf{53.20}
        & 97.14/2.94 & 95.29
        & \textbf{76.37} & 3.88 & -3.21 & 51.50
        & \textbf{61.68} \\

        0.1 & 10
        & 86.32/3.84 & 70.53
        & 55.65/8.22 & 46.58
        & 97.66/1.75 & 95.67
        & 70.93 & 9.01 & -6.11 & 52.92
        & 55.08 \\

        1 & 0.1
        & 87.56/3.61 & 78.14
        & 23.47/6.93 & 25.21
        & 91.43/3.68 & 88.00
        & 63.78 & \textbf{0.26} & 2.42 & 47.15
        & 41.49 \\

        1 & 1
        & 81.09/3.09 & 77.16
        & 20.66/4.82 & 23.64
        & 90.65/4.81 & 89.95
        & 63.58 & 0.31 & \textbf{3.11} & 43.94
        & 40.68 \\

        1 & 10
        & 88.56/5.76 & 76.64
        & 38.96/5.58 & 40.70
        & 91.69/5.61 & 88.47
        & 68.61 & 0.80 & 1.27 & 49.82
        & 52.30 \\
        \bottomrule
    \end{tabular}
    \caption{Loss-weight sensitivity on Land--Space--Air. Except for
    $F_a$ (in units of $10^{-5}$), all scores are percentages. Bold
    marks the best result in each F1 and continual-metric column.
    $\dagger$ marks the setting used in the main experiments.}
    \label{tab:weight_sensitivity}
\end{table*}

We evaluated \(\lambda_{\mathrm{KD}}\in\{0.01,0.1,1\}\) and
\(\lambda_{\mathrm D}\in\{0.1,1,10\}\) on Land--Space--Air. Test results
on that order, including Avg.F1 and joint-test F1, informed loss-weight
selection. The encoder-layer selection also used Sequence I test results.
We fixed \(\lambda_{\mathrm{KD}}=0.1\), \(\lambda_{\mathrm D}=1\), and equal
weights on Pool-1 through Pool-4 across all three cyclic orders. We used
current-domain validation data to rank models within each run.
Because the Sequence I test data informed hyperparameter selection,
the reported Sequence I scores may be subject to selection bias.
In the retrospective grid in Table~\ref{tab:weight_sensitivity}, the
selected weights give the highest Avg.F1 and joint-test F1. The largest
KD weight gives low FOR, with Space F1 ranging from \(23.64\%\) to \(40.70\%\).

\section{Data and Reproducibility}
\label{sec:supp_reproducibility}

\paragraph{Data.}
IRSTD-CP selects target-positive images from the platform annotations
of WideIRSTD \cite{supp-li2025limitirstd}. Each platform has fixed, mutually
disjoint train/validation/test splits of 1,000/140/290 images, for
4,290 images in total. Table~\ref{tab:supp_dataset_metadata} summarizes
the native images and masks before cropping. The platform labels reflect
observation conditions that co-vary with waveband, native resolution, and
foreground extent. The main paper illustrates horizon or oblique views
for Land and Air and a nadir view for Space. These views are schematic.
We provide the image identifiers for each split. The images
and masks come from the original WideIRSTD dataset.

\begin{table}[t]
    \centering
    \small
    \setlength{\tabcolsep}{3.8pt}
    \begin{tabular}{@{}lrrr@{}}
        \toprule
        & Land & Space & Air \\
        \midrule
        Most frequent waveband & LWIR & NIR & LWIR \\
        Images in that waveband & 1,430 & 1,416 & 1,430 \\
        Modal resolution & \(512^2\) & \(1024^2\) & \(256^2\) \\
        Images at modal resolution & 888 & 1,228 & 1,315 \\
        Distinct resolutions & 353 & 5 & 110 \\
        Median foreground pixels & 37 & 74 & 37.5 \\
        Foreground pixel IQR & 18--71.75 & 29--212.5 & 17--58 \\
        Median foreground area (\%) & 0.0211 & 0.00763 & 0.0578 \\
        \bottomrule
    \end{tabular}
    \caption{IRSTD-CP metadata. The 14 remaining Space images are SWIR.
    Foreground statistics use the sum of annotated foreground pixels per
    image. Area normalizes this count by native image area.}
    \label{tab:supp_dataset_metadata}
\end{table}

\paragraph{Training protocol.}
We train DNA-Net with a ResNet-18 backbone for 200 epochs per stage
on \(256\times256\) crops. Each batch contains 16 current images and,
from the second stage onward, 16 replay images. We use Adagrad with
an initial learning rate of 0.05 and cosine annealing to \(10^{-5}\).
The reference environment comprises Ubuntu 20.04, Python 3.8,
PyTorch 1.11.0, CUDA 11.3, and one NVIDIA RTX 3090 (24 GB).

\paragraph{Model selection.}
At each epoch, we evaluate the detector on the current domain's
validation set. We use the highest \(P_d\) among operating points
satisfying \(F_a\leq 5\times10^{-5}\). If none meets this bound, we
use \(P_d\) at the lowest observed \(F_a\). We give priority to epochs
that meet the bound and rank models within each group by \(P_d\).
The selected model scores candidate samples for CDAR. The main
comparison reports the final CP-DVCD scores for Sequence I at the
last epoch of training on Air. Table~\ref{tab:supp_strs} identifies
the model evaluated under each STRS condition.

\paragraph{Random initialization.}
The IRSTD-CP splits are fixed across training runs. The reference
training configuration specifies seed 42. Seed 2027 is reserved
for a separate example in which training and the random-initialization
reference for forward transfer share the same seed. The reported
scores come from the original experiments.

\paragraph{Replay assignment and sampling.}
CDAR groups the current training crops into four equally populated
levels according to their gray-level histogram statistic. We compute
pixel-level F1 at a probability threshold of 0.5, adding \(10^{-8}\)
to both the numerator and denominator. A crop with no target and no
predicted foreground therefore receives a score of 1. Samples from
earlier domains retain their original levels and scores. The combined group
means give the level weights \(1/(\bar{q}_i+0.01)\).
Within each level, CDAR selects the highest-scoring
current samples up to the level budget and merges them with the previous
buffer. It splits each level quota by within-level domain difficulty,
subject to the available counts and a minimum of one image per represented
domain where the budget permits. Within each domain and level,
CDAR retains the samples with the highest F1 scores. The default
buffer capacity is 500 images.
During training, each replay draw of 16 follows the buffer's level
proportions, with largest-remainder rounding and random draws within
levels. The resulting platform counts can change across batches.
The experiments do not isolate the effect of favoring high-F1
samples within each domain and level.

\paragraph{Channel pair selection and weighting.}
We standardize each feature channel for each sample over spatial
positions, using population variance and \(\epsilon=10^{-5}\). We weight
the domain covariances equally. At each training step involving multiple domains, T-DVCD
selects channel pairs separately at the four encoder resolutions.
One-dimensional \(k\)-means (\(k=3\)) initializes its
centers from evenly spaced indices of the sorted distinct covariance
variations and stops on convergence (absolute tolerance \(10^{-6}\)) or
after 25 iterations. If clustering is degenerate, we retain the
50\% of off-diagonal entries with the largest variations. A layer contributes zero if
fewer than two domains are present. STRS min--max normalizes the batch
average of the channel peak-to-mean ratios across channels. Gradients
flow through the sample covariances, with the pair selection and STRS
weights held fixed. For each layer, the normalization
factor is the larger of \(\epsilon\) and the sum of the absolute
pair weights. KD averages squared
differences in teacher and student logits over replay images and
output elements. The stage-1 loss uses current-domain supervision,
and inference uses the final student only.

\section{Evaluation Protocol and Metrics}

\subsection{Target-Level Detection Metrics}
The detector produces logits, which are converted to probabilities by
the sigmoid function. The reported operating point predicts foreground
for probabilities greater than 0.5. We form connected components
using 8-connectivity on the prediction and ground-truth masks
\cite{supp-ni2025p2p,supp-ni2026rethink}. For each ground-truth component,
we match the closest unmatched predicted centroid at a Euclidean
distance strictly below three pixels. Matched predictions are true
positives (TPs). Unmatched predictions are false positives (FPs),
and unmatched ground-truth objects are false negatives (FNs). Thus,
\begin{equation}
    P_d=\mathrm{Recall}=\frac{N_{TP}}{N_{TP}+N_{FN}}
    \label{eq:det_recall_pd}
\end{equation}
\begin{equation}
    \mathrm{Precision}=\frac{N_{TP}}{N_{TP}+N_{FP}}
    \label{eq:det_precision}
\end{equation}
and the target-level F1 score is
\begin{equation}
    \mathrm{F1}=\frac{2\cdot \mathrm{Precision}\cdot P_d}
    {\mathrm{Precision}+P_d}
    \label{eq:det_f1}
\end{equation}
The fraction of pixels that belong to unmatched predicted
components gives the false-alarm rate
\begin{equation}
    F_a=\frac{N_{\mathrm{false\text{-}alarm\ pixels}}}
    {N_{\mathrm{all\ pixels}}}
    \label{eq:false_alarm}
\end{equation}

\subsection{Continual-Learning Metrics}
We evaluate all observed domains after each stage and additionally test an unseen domain immediately before learning it to measure forward transfer. Following the standard continual-learning evaluation matrix \cite{supp-lopezpaz2017gem,supp-diaz2018metrics}, the mean target-level F1 over all domains observed by stage $t$ is
\begin{equation}
    \mathrm{Avg.F1}_t=\frac{1}{t}\sum_{d=1}^{t}R_{t,d}
    \label{eq:avg_f1}
\end{equation}
where $R_{t,d}$ is the target-level F1 on domain $d$ after training on domain $t$. The average forgetting rate (FOR) is
\begin{equation}
    \mathrm{FOR}=\frac{1}{T-1}\sum_{d=1}^{T-1}
    \left(\max_{k\in\{d,\ldots,T-1\}}R_{k,d}-R_{T,d}\right)
    \label{eq:avg_forgetting}
\end{equation}
A smaller FOR indicates less degradation on historical domains. Backward transfer (BWT) is
\begin{equation}
    \mathrm{BWT}=\frac{1}{T-1}\sum_{d=1}^{T-1}
    \left(R_{T,d}-R_{d,d}\right)
    \label{eq:bwt}
\end{equation}
Negative BWT indicates a decrease relative to the score immediately after learning an old domain. To measure forward transfer (FWT), we compare the detector's F1 on
each new domain immediately before learning it with the F1 of a
randomly initialized detector. We average the differences across
these domains,
\begin{equation}
    \mathrm{FWT}=\frac{1}{T-1}\sum_{d=2}^{T}
    \left(R_{d-1,d}-b_d\right)
    \label{eq:fwt}
\end{equation}
where $b_d$ is the target-level F1 of a randomly initialized detector on domain $d$. The joint test aggregates TP, FP, FN, and the pixel counts over all three test sets using the final detector. This evaluation does not require a platform label.

\subsection{Stage-wise Results and Forward Transfer}
\label{sec:supp_stagewise_results}

Table~\ref{tab:supp_stage_matrix} reports target-level F1 after each
stage of Sequence I for four methods in the main comparison. The random-initialization
reference F1 scores used for FWT are \(b_{\mathrm{Space}}=0.0091\%\) and
\(b_{\mathrm{Air}}=1.1377\%\). For CP-DVCD, the two FWT terms use the
stage-1 Space score of \(26.60\%\) and the stage-2 Air score of \(77.54\%\).
The Space score rises to \(58.67\%\) after training on Space, then drops
to \(53.20\%\) after training on Air. These measurements distinguish
pre-training performance from the \(5.47\)-point drop after learning the
final platform. Fine-tuning FWT is \(43.20\%\) using the same baseline
and the unrounded matrix.

\begin{table}[t]
    \centering
    \small
    \begin{tabular}{@{}llrrr@{}}
        \toprule
        Method & Stage & Land & Space & Air \\
        \midrule
        \multirow{3}{*}{Fine-tuning}
          & Land & 74.40 & \(32.46^{*}\) & \(76.40^{*}\) \\
          & Space & 36.80 & 59.87 & \(55.08^{*}\) \\
          & Air & 57.01 & 28.55 & 95.95 \\
        \midrule
        \multirow{3}{*}{Active-DDC}
          & Land & 82.37 & \(34.36^{*}\) & \(77.98^{*}\) \\
          & Space & 71.52 & 45.52 & \(71.50^{*}\) \\
          & Air & 71.87 & 43.86 & 91.46 \\
        \midrule
        \multirow{3}{*}{CP-DVCD}
          & Land & 81.59 & \(26.60^{*}\) & \(74.68^{*}\) \\
          & Space & 82.93 & 58.67 & \(77.54^{*}\) \\
          & Air & 80.64 & 53.20 & 95.29 \\
        \midrule
        \multirow{3}{*}{Joint Training}
          & Land & 79.79 & \(36.52^{*}\) & \(75.54^{*}\) \\
          & Space & 84.86 & 59.40 & \(80.29^{*}\) \\
          & Air & 83.72 & 57.41 & 96.92 \\
        \bottomrule
    \end{tabular}
    \caption{Sequence I target-level F1 matrices (in percent).
    Asterisks mark platforms absent from training at that stage. FWT
    uses the first row's Space and second row's Air entries per method.}
    \label{tab:supp_stage_matrix}
\end{table}

\subsection{Target-Level Precision in Sequence I}
\label{sec:supp_precision}

The main comparison reports \(P_d\), \(F_a\), and F1 at the same
probability threshold. Table~\ref{tab:supp_precision} makes the associated
target-level precision explicit. We recover it from the tabulated
values as \(P_d\,\mathrm{F1}/(2P_d-\mathrm{F1})\). The one-decimal
values are approximate because the inputs are rounded. Target-level
precision describes the fraction of matched predicted objects.
\(F_a\) measures the image area of unmatched predicted objects.

\begin{table}[t]
    \centering
    \small
    \begin{tabular}{@{}lrrrr@{}}
        \toprule
        Method & Land & Space & Air & Joint \\
        \midrule
        Joint Training & 78.6 & 60.4 & 95.7 & 68.0 \\
        Fine-tuning & 52.3 & 43.8 & 93.6 & 55.8 \\
        EWC & 51.8 & 40.0 & 91.5 & 51.0 \\
        ABR & 2.9 & 7.5 & 53.1 & 6.8 \\
        InMedicalReplay & 67.6 & 41.1 & 75.2 & 53.0 \\
        DAA-ICE & 40.8 & 23.0 & 91.8 & 29.8 \\
        GSMF-RS-DIL & 50.5 & 20.5 & 84.5 & 29.7 \\
        Active-DDC & 61.2 & 39.2 & 88.6 & 51.3 \\
        CP-DVCD & 74.4 & 49.0 & 93.5 & 57.2 \\
        \bottomrule
    \end{tabular}
    \caption{Approximate target-level precision (\%) reconstructed
    from the rounded \(P_d\) and F1 values for Land--Space--Air.}
    \label{tab:supp_precision}
\end{table}

\section{Additional Results}
\label{sec:supp_additional_results}

\subsection{Repeated Runs}
\label{sec:supp_repeated_runs}

Table~\ref{tab:supp_repeats} summarizes three recorded training runs
per method for Sequence I. Values are the mean and sample standard
deviation over runs. The random seed could not be verified for every run. The CP-DVCD run reported in the main paper reaches
\(76.37\%\) Avg.F1. The two other runs reach \(71.47\%\) and \(73.78\%\).
The corresponding FOR values are \(3.88\%\), \(9.36\%\), and \(5.52\%\).
Across these runs, CP-DVCD has higher mean Avg.F1 than Active-DDC
(\(73.88\%\) versus \(68.07\%\)), with a larger sample standard
deviation (2.45 versus 1.36 percentage points).

\begin{table}[t]
    \centering
    \small
    \begin{tabular}{@{}lcc@{}}
        \toprule
        Metric & Active-DDC & CP-DVCD \\
        \midrule
        Land F1 & \(69.24\pm3.87\) & \(76.64\pm3.47\) \\
        Space F1 & \(44.60\pm1.64\) & \(50.05\pm4.01\) \\
        Air F1 & \(90.39\pm1.74\) & \(94.94\pm0.50\) \\
        Avg.F1 & \(68.07\pm1.36\) & \(73.88\pm2.45\) \\
        FOR & \(7.96\pm3.77\) & \(6.26\pm2.81\) \\
        \bottomrule
    \end{tabular}
    \caption{Sequence I results across three recorded runs per method
    (percent, mean \(\pm\) sample standard deviation).}
    \label{tab:supp_repeats}
\end{table}

\subsection{Replay Composition, Quotas, and Capacity}
\label{sec:supp_replay_diagnostics}

The main replay-selector study uses a common DNA-Net detector, 200
epochs per domain, a 500-image cap, \(\lambda_{\mathrm{KD}}=1\), and
T-DVCD disabled. At the beginning of Air training, Random, Sort, and
CDAR buffers contain Land/Space counts of 173/327, 318/182, and
229/271, respectively. CDAR's Land/Space counts across increasing
complexity levels are \(55/51\), \(56/58\), \(58/62\), and \(60/100\).
At this budget, CDAR gives \(67.69\%\) Avg.F1 compared with \(67.51\%\)
for ABR, and \(50.34\%\) joint-test F1. These results characterize the
selectors in this shared setting.

We compared equal and difficulty-aware domain quotas within each
complexity level, using the same level budgets and loss weights.
With equal quotas, Avg.F1, FOR, BWT, and FWT were \(67.12\%\),
\(5.22\%\), \(-5.22\%\), and \(51.93\%\), respectively. With
difficulty-aware quotas, the corresponding scores were \(76.37\%\),
\(3.88\%\), \(-3.21\%\), and \(51.50\%\). We could not verify that the
two runs used the same random seed and model selection criterion.
The differences therefore cannot be attributed solely to the quota rule.

\begin{table}[t]
    \centering
    \small
    \setlength{\tabcolsep}{3pt}
    \begin{tabular}{@{}rrrrrr@{}}
        \toprule
        Images & Payload & Avg.F1 & FOR & BWT & FWT \\
        \midrule
        300 & 243.75 & 69.37 & 7.05 & \(-6.14\) & 52.54 \\
        500 & 406.25 & 76.37 & 3.88 & \(-3.21\) & 51.50 \\
        800 & 650.00 & 73.64 & 2.91 & \(-3.01\) & 52.88 \\
        \bottomrule
    \end{tabular}
    \caption{Replay capacities on Sequence I. Scores are percentages.
    Payload is estimated in MiB at 0.8125 MiB per stored sample, excluding
    additional storage overhead.}
    \label{tab:supp_capacity}
\end{table}

Table~\ref{tab:supp_capacity} shows that 500 images give the highest
Avg.F1 among these three settings, while 800 images give the lowest FOR.
A 500-image buffer is 50\% of the available historical training images
at the first increment and 25\% at the final increment. Fine-tuning
retains no historical samples. At the final stage, the offline Joint
Training reference accesses 2,000 historical training images in
addition to the 1,000 current images. Under the same payload convention,
2,000 images would correspond to 1,625 MiB of equivalent sample payload.
This figure measures data access for the offline reference, whose
training procedure pools the original images.

\subsection{Complexity and Detection Difficulty}
\label{sec:supp_complexity_diagnostic}

Using a fixed Space-stage detector, we compare the variance-weighted entropy
statistic \(H(x)\) \cite{supp-hou2015infrared} with intensity entropy, intensity variance, mean
gradient magnitude, and frequency energy on 500 retained Land samples
and 1,000 Space samples. Table~\ref{tab:supp_complexity} reports
Spearman correlation with \(1-q(x)\), where \(q(x)\) is per-image pixel
F1. Mean Space F1 across the four \(H(x)\) levels, from low to high, is
\(78.10\%\), \(72.44\%\), \(63.56\%\), and \(38.98\%\). Correlations on
Land are weak for all tested measures. Offline buffer selection by
variance and by \(H(x)\) shares 470 of 500 retained samples.
The simulated \(H(x)\) buffer includes 167 crops without foreground.
The histogram statistic is a whole-image
proxy that can also respond to radiometric scaling. This analysis uses
a fixed detector and evaluates association with difficulty. A matched
end-to-end comparison of alternative statistics remains open.

\begin{table}[t]
    \centering
    \small
    \begin{tabular}{@{}lrrr@{}}
        \toprule
        Statistic & Land & Space & Macro mean \\
        \midrule
        Entropy & \(-0.0831\) & 0.4071 & 0.1620 \\
        Variance & \(-0.0717\) & 0.4461 & 0.1872 \\
        Gradient & \(-0.0143\) & 0.4287 & 0.2072 \\
        Frequency energy & 0.0589 & \(-0.3702\) & \(-0.1556\) \\
        \(H(x)\) & \(-0.0855\) & 0.4485 & 0.1815 \\
        \bottomrule
    \end{tabular}
    \caption{Offline rank correlation between image-level statistics
    and detection difficulty. The macro mean weights the two platforms
    equally.}
    \label{tab:supp_complexity}
\end{table}

\subsection{Ground-Truth-Referenced Covariance Diagnostics}
\label{sec:supp_covariance_diagnostic}

We freeze the Space-stage CP-DVCD detector and analyze nine batches
of 280 validation images (140 Land, 140 Space). Ground-truth masks
separate target regions, surrounding neighborhoods, and background
for this diagnostic. The training-time mask and STRS use features
and training domain IDs. For each feature layer, we compare the
absolute Land--Space difference in background-conditioned channel
statistics for selected pairs with that for an equal number of
unselected pairs matched on covariance magnitude. We also rank
selected pairs by target-to-local-background coactivation contrast.
Table~\ref{tab:supp_covariance_diagnostic} reports the mean of the
per-batch background ratios and the difference in relative protection
\(1-P_l\) between the top 20\% by target contrast and the remaining
selected pairs.

\begin{table}[t]
    \centering
    \small
    \begin{tabular}{@{}lcc@{}}
        \toprule
        Encoder layer & \shortstack{Background\\ratio}
                      & \shortstack{Protection\\difference} \\
        \midrule
        Pool-1 & 2.42 & 0.175 \\
        Pool-2 & 2.83 & 0.215 \\
        Pool-3 & 2.89 & 0.239 \\
        Pool-4 & 2.77 & 0.138 \\
        \bottomrule
    \end{tabular}
    \caption{Validation diagnostics for a frozen Space-stage model.
    Values are unweighted means over nine batches.}
    \label{tab:supp_covariance_diagnostic}
\end{table}

Selected pairs have larger background differences in this diagnostic,
and pairs with higher target contrast receive more relative protection
within the selected set. Local clutter can also generate strong
peaks. These associations are specific to the evaluated model and
do not establish a causal effect on detection performance.

\subsection{STRS With Knowledge Distillation}
\label{sec:supp_strs}

Table~\ref{tab:supp_strs} gives the model selection criteria for the
two rows of the main module ablation with CDAR, KD, and T-DVCD
enabled. Both runs used the same
memory budget, loss weights, and training schedule. The scores
without STRS come from the model selected by validation performance
in the final stage. The scores with STRS come from the model at the
final epoch. The difference in model selection prevents us from
attributing the full performance gap to STRS.

\begin{table}[t]
    \centering
    \small
    \setlength{\tabcolsep}{3pt}
    \begin{tabular}{@{}llrrrr@{}}
        \toprule
        STRS & Selection & Avg.F1 & FOR & BWT & FWT \\
        \midrule
        Off & Validation & 71.64 & 6.54 & \(-5.44\) & 49.17 \\
        On & Final epoch & 76.37 & 3.88 & \(-3.21\) & 51.50 \\
        \bottomrule
    \end{tabular}
    \caption{Sequence I results (\%) with and without STRS.
    The selection column identifies the final-stage model evaluated
    in each condition.}
    \label{tab:supp_strs}
\end{table}

\section{Training, Storage, and Inference Cost}
\label{sec:supp_efficiency}

\paragraph{Training.}
We measure training time on an RTX 3090 for CDAR+KD with and
without T-DVCD and STRS. For each stage, both conditions start with
the same model and replay buffer from the preceding stage. Both settings use \(256\times256\)
crops, 16 current and 16 replay samples, and a KD weight of 0.1.
We use 10 warm-up steps and 50 timed optimizer steps, repeated
three times. The timing includes replay sampling, GPU transfer,
forward and backward passes, and optimizer updates. Data loading and
cropping, validation, model saving, and replay buffer construction
are excluded from the timing measurements. The measured per-step increases are
6.13\% (Space) and 6.37\% (Air).
Table~\ref{tab:supp_train_cost} reports peak GPU memory allocated
to tensors and total memory reserved by CUDA.

\begin{table}[t]
    \centering
    \small
    \setlength{\tabcolsep}{3pt}
    \begin{tabular}{@{}llrrr@{}}
        \toprule
        Stage & T-DVCD/STRS & ms/step & Alloc. & Reserv. \\
        \midrule
        Space & Off & 736.871 & 16.320 & 18.453 \\
        Space & On  & 782.055 & 16.374 & 20.709 \\
        Air   & Off & 736.766 & 16.320 & 19.078 \\
        Air   & On  & 783.678 & 16.373 & 20.711 \\
        \bottomrule
    \end{tabular}
    \caption{Reference training-step measurements on an RTX 3090.
    Peak allocated and reserved memory are in GiB.}
    \label{tab:supp_train_cost}
\end{table}

\paragraph{Storage and inference.}
In the efficiency experiment, each 500-sample replay buffer
required 406.25 MiB for the stored tensors and occupied 406.54 MiB
on disk. The final student
has 4,696,888 parameters. We measure its FP32 forward pass for
synthetic inputs already on an RTX 3090, with batch size one and
synchronization around inference. Latency excludes loading, preprocessing,
and transfer. The FLOP estimate counts convolution and linear operations
with two FLOPs per multiply--accumulate.

\begin{table}[t]
    \centering
    \small
    \begin{tabular}{@{}lrrr@{}}
        \toprule
        Input & Approx. GFLOPs & ms/image & Alloc. (GiB) \\
        \midrule
        \(256\times256\)   & 27.860  & 25.305  & 0.202 \\
        \(512\times512\)   & 111.440 & 129.933 & 0.381 \\
        \(1024\times1024\) & 445.762 & 521.881 & 1.408 \\
        \bottomrule
    \end{tabular}
    \caption{Student-only inference measurements on an RTX 3090
    using fixed synthetic input sizes.}
    \label{tab:supp_inference_cost}
\end{table}

In a separate experiment on a 32 GB virtual GPU, Active-DDC required
666.668 ms per step on Space and 667.553 ms on Air. Offline Joint
Training required 268.178 ms per step. Differences in hardware and
training protocols limit direct comparison with the RTX 3090 timings. Epoch cost also depends on the
number of updates and on operations outside the measured interval.

\raggedbottom

% Supplementary references use distinct keys to keep the two lists independent.
\FloatBarrier

\end{document}